%% file: main.tex
\documentclass[letterpaper,journal]{IEEEtran}
\input{preamble}

\hypersetup{pdftitle={Preserving Open-Vocabulary Semantics in Binary Head One-Stage Detectors}}

\title{Preserving Open-Vocabulary Semantics in Binary Head One-Stage Detectors}

\author{Baichen Fan, Chongxi Meng, Zhipeng Wang, and Bin He%
\thanks{Corresponding author: Bin He.}%
\thanks{All four authors are with the National Key Laboratory of Autonomous Intelligent Unmanned Systems, Tongji University, Shanghai 201210, China, the Frontiers Science Center for Intelligent Autonomous Systems, Shanghai 201210, China, and the College of Electronics and Information Engineering, Tongji University, Shanghai 201804, China. Contact e-mails are \mbox{fibonabci@tongji.edu.cn} (B. Fan), \mbox{chongximeng@tongji.edu.cn} (C. Meng), \mbox{wangzhipeng@tongji.edu.cn} (Z. Wang), and \mbox{hebin@tongji.edu.cn} (B. He).}}
\begin{document}
\maketitle
\bstctlcite{refstyle}
\begin{abstract}
Open-vocabulary object detection (OVOD) recognizes objects beyond a fixed training vocabulary, a capability valuable for embodied agents, mobile robots, and other edge perception systems, where computational resources are often limited. Binary quantization can reduce arithmetic cost, but applying it to dense prediction leaves two challenges: the head still processes every feature location, and quantization can perturb the region--text rankings needed for novel-category recognition. To address these issues, we propose Dense Alignment with a Single-stage Head (\textbf{DASH}), a binary-head OVOD approach. Specifically, the Lightweight Cross-Interaction Head (\lci) replaces repeated dense convolutional towers with a compact design to reduce head computation. Dense Semantic Alignment (\dsa) further aligns frozen crop semantics with proposal-assigned dense locations while retaining pooled-proposal supervision, thereby aligning the distillation process with the detector’s location-wise readout. On OV-COCO with ViT-B/16, \bidash{} achieves 35.6 novel AP$_{50}$, compared with 36.5 for FP \dash{} and 32.1 for the matched 1-bit OV-FCOS, retaining 97.64\% of its full-precision accuracy. Dense supervision also improves top-five class recall at novel-object centers after head binarization. On OV-LVIS, rare-category box AP drops from 19.9 to 16.6 after head binarization. On an ARM phone, its bit-packed head runs 3.82$\times$ faster than the full-precision DASH head.

\end{abstract}

\section{Introduction}

Open-vocabulary object detection (OVOD) combines localization with language-aligned visual semantics, enabling recognition beyond a fixed training vocabulary. This capability is important for embodied agents, mobile robots, and other edge perception systems, where deployed models may encounter categories not fixed during detector training. Yet these platforms operate under constrained computation and memory budgets, while current vision--language detectors remain costly. Low-bit inference can significantly reduce arithmetic cost, but simply lowering the bit width may degrade the region--text semantics required for novel-category recognition. We therefore explore whether an OVOD detector can use a head with 1-bit weights and activations while maintaining accurate recognition of novel categories.

Existing OVOD methods mainly follow proposal-based two-stage detectors, such as ViLD, RegionCLIP, and CLIPSelf \cite{gu2022vild,zhong2022regionclip,wu2024clipself}, or query-based and end-to-end detectors, such as DeCo-DETR, OV-DQUO, and OWL-ViT \cite{wang2026deco,wang2025ovdquo,minderer2022owlvit}. Two-stage detectors rely on proposal generation, RoIAlign, and per-proposal prediction. Previous efficiency studies have shown that the per-RoI head remains a major computational bottleneck even when the backbone is substantially reduced \cite{li2017lighthead,qin2019thundernet}. In a low-bit detector, RoI sampling and interpolation typically remain full precision, reducing the gains from low-bit quantization. Query-based detectors perform prediction through attention-based token or query interactions, which can require specialized quantization and higher-precision attention activations to avoid performance degradation \cite{aqdetr2024}. A dense one-stage detector avoids this per-RoI computation, but its classification and regression towers still process every feature-pyramid location.
\begin{figure}[t]
\centering
\includegraphics[width=1\columnwidth]{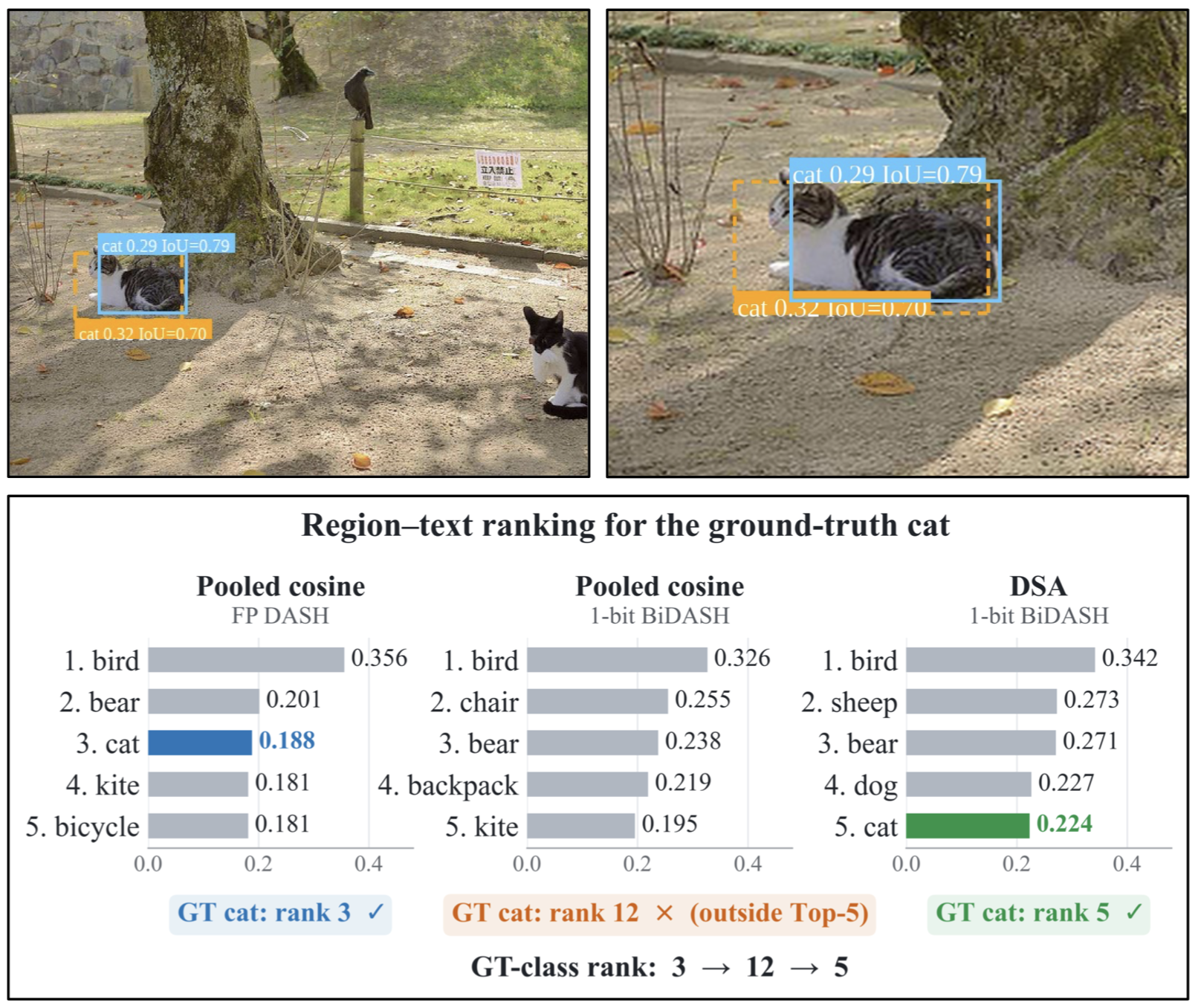}
\caption{Preservation of semantic ranking. For the novel-category cat, pooled-cosine supervision yields a ground-truth class rank of 3 with FP \dash{}, but the rank drops to 12 after converting the head to 1 bit. With \dsa{}, the ground-truth class returns to the Top-5 under 1-bit \bidash{}. The corresponding detection also better matches the object boundary, improving IoU from 0.70 (orange dashed box) to 0.79 (blue solid box).}
\vspace{-10pt}
\label{fig:motivation_figure}
\end{figure}
This repeated computation is what makes a 1-bit head attractive. With binary weights and activations, a convolution accumulates its products across channels with a packed XNOR and a population count. The same constraint also limits what each activation can carry into the next layer. For an open-vocabulary head, what matters is whether the resulting feature still ranks the correct novel class above competing text embeddings. We therefore retain the pooled-proposal cosine constraint from CLIPSelf~\cite{wu2024clipself} and instantiate an open-vocabulary FCOS~\cite{tian2019fcos} detector, denoted OV-FCOS, as the standard one-stage baseline for head binarization. This constraint acts on pooled region features, whereas OV-FCOS predicts region--text scores at individual locations.

To address these problems, we propose Dense Alignment with a Single-stage Head (\dash). We first introduce the Lightweight Cross-Interaction Head (\lci), which replaces the densely stacked FCOS towers with a lightweight design that decomposes feature interaction into local spatial mixing, channel transformation, and global-context vector interaction. We further propose Dense Semantic Alignment (\dsa), which pulls each proposal-assigned location toward its corresponding crop embedding and separates it from filtered negative crop embeddings, while retaining the pooled-proposal cosine constraint. As shown in Figure~\ref{fig:motivation_figure}, the ground-truth category drops from rank 3 to rank 12 after binarization under pooled-cosine supervision; DSA restores it to the Top-5 and improves the detection IoU from 0.70 to 0.79. The resulting full-precision detector is \dash{}, and its 1-bit head variant is \bidash{}.

Experiments on OV-COCO with ViT-B/16 show that \bidash{} retains 97.64\% of the full-precision novel AP$_{50}$ and outperforms the matched 1-bit OV-FCOS baseline by 3.5 points. Changing the head design or the supervision alone lowers the novel AP$_{50}$ loss from binarization from 4.7 to 2.4 points, and the two together lower it to 0.9 points. We further evaluate rare categories on OV-LVIS and time a bit-packed implementation on an ARM phone, where head latency falls from 2125 to 556 ms.

Our contributions are threefold:
\begin{itemize}
\item We introduce \lci{}, a compact one-stage head that decomposes feature interaction into local spatial mixing, channel transformation, and global-context vector interaction to reduce head workload while preserving dense prediction capacity.
\item We propose \dsa{}, which aligns assigned dense locations with frozen crop semantics while retaining the pooled-proposal cosine constraint.

\item To our knowledge, we present the first controlled study of 1-bit detection-head binarization for OVOD, with matched FP/1-bit comparisons, bit-aware complexity accounting, and measured bit-packed latency on ARM.

\end{itemize}

\section{Related Work}

\paragraph{Open-vocabulary object detection.}
CLIP established a transferable vision–language embedding space for zero-shot recognition with natural-language class descriptions \cite{radford2021clip}. OVOD adapts this semantic space to localized recognition. OVR-CNN pioneered this task by leveraging image captions in addition to box annotations \cite{zareian2021ovrcnn}. ViLD established VLM-to-region distillation within a two-stage detector to achieve strong open-vocabulary performance \cite{gu2022vild}. Following this, RegionCLIP moved image–text pretraining to the region level \cite{zhong2022regionclip}, and Detic expanded detector vocabularies with image-level supervision \cite{zhou2022detic}. More recently, CLIPSelf improved feature alignment by self-distilling from frozen CLIP teachers \cite{wu2024clipself}. Subsequent two-stage works continue to improve accuracy: NoOVD addresses novel-category suppression in RPN through VLM-guided self-distillation \cite{zhang2026noovd}, while TLDet addresses region–word misalignment and redundant distillation through low-rank proposal filtering and core-tensor distillation, respectively \cite{liang2026tldet}. At inference, NoOVD rescores proposals to improve recall for novel categories. Despite their accuracy, these methods rely on the proposal-and-RoI pipeline. Previous efficiency studies identify the per-RoI head as a major computational bottleneck \cite{li2017lighthead,qin2019thundernet}. From a quantization perspective, proposal-dependent RoIAlign operations typically remain full precision, limiting the coverage of low-bit acceleration.

In parallel, end-to-end detection formulations have been explored. OWL-ViT and OV-DETR apply query-based or text-conditioned architectures \cite{minderer2022owlvit,zang2022ovdetr}. Subsequent works such as Grounding DINO, DeCo-DETR, and OV-DQUO further improve performance through enhanced decoder or grounding designs \cite{liu2024groundingdino,wang2026deco,wang2025ovdquo}. However, these attention-based token or query interactions present distinct quantization challenges. AQ-DETR reduces the effect of low-bit quantization on transformer queries and attention through auxiliary queries and layer-wise distillation \cite{aqdetr2024}.

Recent one-stage OVOD systems such as YOLO-World demonstrate the efficiency of dense open-vocabulary prediction \cite{cheng2024yoloworld}, but remain full precision in their released implementations. FCOS formulates object detection as dense, anchor-free classification and regression over feature-pyramid locations \cite{tian2019fcos,lin2017fpn}. Dense detectors such as RetinaNet and FCOS apply prediction towers uniformly across feature pyramids \cite{lin2017focalloss,tian2019fcos,lin2017fpn}, while EfficientDet reduces detection cost through compound scaling and lightweight feature fusion \cite{tan2020efficientdet}. This static architecture avoids proposal selection and RoIAlign, making it well-suited for 1-bit weights and activations. We therefore adopt the single-stage paradigm to conduct a controlled study of head-level binarization, establishing a baseline that prior OVOD literature has not systematically characterized. Throughout this study, the text representation and the feature pyramid stay fixed while the head varies.

\paragraph{Dense vision--language alignment and distillation.}
DenseCLIP adapts CLIP to dense prediction through pixel--text score maps and context-aware prompting \cite{rao2022denseclip}. CLIPSelf transfers frozen CLIP crop semantics to localized representations by aligning each crop embedding with the corresponding pooled proposal feature from the student \cite{wu2024clipself}. This pooled-proposal supervision is natural for two-stage detectors, but one-stage heads read scores directly from individual FPN locations without an explicit region-pooling stage. HierKD distills instance- and image-level knowledge into a one-stage detector \cite{ma2022hierkd}. EdaDet aligns early dense features with language through object-level supervision \cite{shi2023edadet}. Our \dsa{} retains this pooled-proposal cosine constraint as a semantic anchor, and additionally applies dense InfoNCE between proposal-assigned locations and frozen crop embeddings. This pulls each dense location toward its matched crop semantics while separating it from filtered teacher negatives \cite{oord2018cpc}.

\paragraph{Binarization and efficiency in object detection.}
Binary neural networks (BNNs) reduce arithmetic cost by replacing full-precision operations with 1-bit weights and activations \cite{courbariaux2016binaryconnect,rastegari2016xnornet}. Subsequent advances improve training stability and information retention through learned quantizers, real-valued shortcuts, and gradient approximation techniques \cite{liu2020reactnet,qin2020irnet}. Most BNN advances have been developed and evaluated on image classification. Extending binarization to object detection is more challenging because quantization errors affect both classification scores and bounding-box regression.

Early detector quantization methods focused on closed-set benchmarks. FQN identified instability in low-bit fine-tuning and proposed training recipes for fully quantized 4-bit detectors \cite{li2019fqn}. For the more aggressive 1-bit setting, BiDet introduced information-bottleneck designs to suppress false positives in binary detectors \cite{wang2020bidet}, while AQD enabled integer-only inference through multi-level batch normalization \cite{aqd2021}. More recently, Q-DETR addressed query information distortion in low-bit DETR through distribution rectification distillation \cite{xu2023qdetr}, and Reg-PTQ proposed regression-specialized post-training quantization for modern detection architectures \cite{ding2024regptq}. 

Complementing these quantization efforts, lightweight detection heads and efficient convolutions reduce full-precision computation \cite{li2017lighthead,chen2023fasternet} and can be combined with low-bit inference. Existing detector quantization methods largely target closed-set detection and aim to preserve detection accuracy over a fixed category set. QATMA distills region--text and region--region similarities during quantization-aware training and evaluates both whole-model and head-only W4A4 settings \cite{park2026cr}. That leaves the more aggressive 1-bit regime of a vision-centric head unexplored. In DASH, we distill crop embeddings into dense backbone features before quantization and freeze that backbone, so we can vary the head precision alone. OVOD additionally relies on region--text similarities to recognize novel categories, yet standard closed-set detection quantization objectives do not account for preserving the relative ranking of these similarities, which is the very mechanism that enables open-vocabulary generalization. We therefore study how 1-bit head quantization perturbs dense open-vocabulary similarity rankings, and introduce architectural and distillation strategies to preserve semantic order under binary constraints.

\section{Method}

\subsection{Problem Setting and DASH Overview}

We address open-vocabulary object detection: given an image \(I\in\mathbb{R}^{3\times H\times W}\), the detector predicts a set of bounding boxes \(\{(x_k, y_k, w_k, h_k)\}\) and their corresponding class labels \(l_k\), including categories not seen during training. We adopt an anchor-free, single-stage formulation over a feature pyramid \cite{lin2017fpn,tian2019fcos}. The regression tower predicts box offsets and centerness. The classification tower projects each location into the vision-language embedding space and scores it against frozen CLIP text embeddings, enabling recognition of both base and novel categories.

We build the detector with a CLIP image encoder as backbone, a four-level FPN, and our proposed \lci{}. The \lci{} replaces the standard dense prediction towers with a compact topology that decomposes feature interaction into local spatial mixing, channel transformation, and global-context vector interaction. FP \dash{} and its 1-bit variant \bidash{} share identical backbone, FPN, text embeddings, and post-processing.

\begin{figure*}[t]
\vspace{-18pt}
\centering
\includegraphics[width=0.98\textwidth]{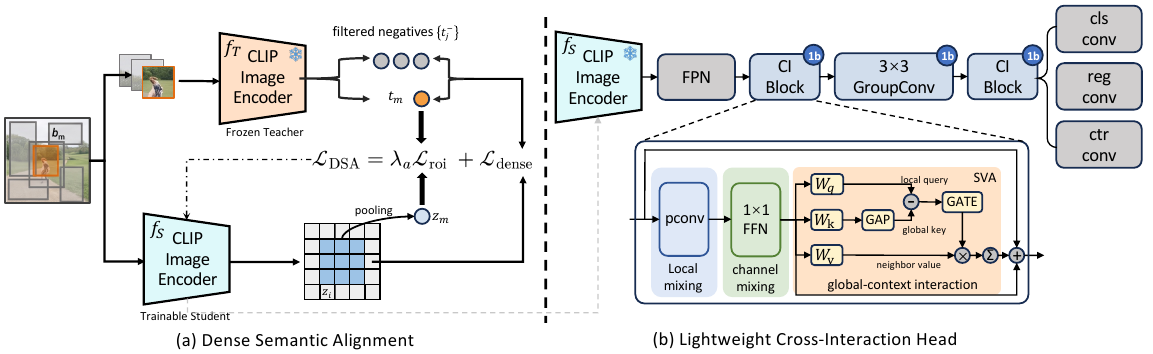}
\caption{Overview of DASH. The framework explicitly decouples representation learning from head optimization. In Phase 1, dense-location and pooled-proposal supervision distill frozen crop semantics into a full-image CLIP backbone. In Phase 2, this distilled backbone is frozen, and a full-precision FPN and the lightweight LCI-Head are trained. Finally, BiDASH binarizes only the specified head operators.}
\vspace{-10pt}
\label{fig:pipeline}
\end{figure*}

DASH is trained in two sequential phases. Phase 1 distills frozen crop semantics into the backbone \(f_S\) via \dsa{} (detailed in Section~\ref{sec:dsa}); only \(f_S\) is updated. Phase 2 freezes \(f_S\) and trains the FPN and \lci{} jointly. In the 1-bit variant \bidash{}, the specified Conv/Linear operations in the \lci{} are binarized to 1-bit while the backbone and FPN remain full precision. Figure~\ref{fig:pipeline} illustrates the pipeline.

\subsection{Dense Semantic Alignment}

\label{sec:dsa}

Dense Semantic Alignment (\dsa) is the Phase-1 student-backbone distillation objective. Let $f_T$ be the frozen EVA02-CLIP crop teacher and $f_S$ the full-image student backbone. For a proposal set $\mathcal{P}=\{m\}_{m=1}^{M}$, each proposal $m$ defines a crop $c_m$; the frozen teacher encodes $c_m$ and we denote its normalized CLS token as $t_m\in\mathbb{R}^{C}$. The student processes the full image once and produces a dense feature map $Z\in\mathbb{R}^{C\times H'\times W'}$; we denote the feature at spatial location $i$ as $z_i$. Only the student backbone is updated in this phase.

For OV-COCO, the proposals come from the CLIPSelf RPN trained on the 48 base classes. We discard their labels and scores and use them only to supply crop targets during distillation. Inference runs the dense detector directly.

\paragraph{Dense-location assignment.}
For each proposal $m$ with box $b_m=(x,y,w,h)$, we define a centered box $C(b_m)$ that shares the same center and scales the width and height by $\eta=0.6$. We then map $C(b_m)$ to the feature grid of $Z$ according to the feature stride. For each proposal $m$, the assigned set is \(\mathcal{A}_m=\{i: u_i\in C(b_m)\}\), where $u_i\in\mathbb{R}^2$ is the coordinate of the $i$-th feature location in the image plane. Each location in $\mathcal{A}_m$ is assigned the teacher target $t_m$. When centered boxes overlap, we assign the location to the smaller proposal to prevent large boxes from overwriting fine-grained targets.

\paragraph{Teacher-filtered dense contrast.}

For each assigned location $z_i$, we construct a dense InfoNCE objective~\cite{oord2018cpc} using filtered negatives. Negatives are drawn from proposals $j\ne m$ that pass two filters: a semantic filter $t_m^\top t_j < \kappa$, which avoids forcing apart semantically similar features, and a spatial filter $\operatorname{IoU}(b_m,b_j)<\nu$, which excludes heavily overlapping proposals. We use $\kappa=0.7$ and $\nu=0.3$ in the main comparisons.

In the cosine objective below, $z_i$ is the unit-normalized location feature and each $t_j$ is a unit-normalized teacher embedding.

The filtered negative set is
\begin{equation}
\mathcal{N}_m=\{j\ne m \mid t_m^\top t_j<\kappa,\; \operatorname{IoU}(b_m,b_j)<\nu\}.
\end{equation}
For each assigned location, the loss is
\begin{equation}
\ell_{i,m}=-\log
\frac{\exp(z_i^\top t_m/\tau)}
{\exp(z_i^\top t_m/\tau)+
\sum_{j\in\mathcal{N}_m}\exp(z_i^\top t_j/\tau)},
\label{eq:dsa_infonce}
\end{equation}
with $\tau=0.07$. We average $\ell_{i,m}$ over all assigned locations to obtain $\mathcal{L}_{\mathrm{dense-InfoNCE}}$. If no valid negatives pass the filters for proposal $m$, we fall back to the positive cosine loss $1-z_i^\top t_m$.

\paragraph{Pooled-proposal semantic constraint.}
Dense InfoNCE acts on individual locations. In parallel, we retain the pooled-proposal cosine constraint inherited from CLIPSelf. For proposal $m$, RoIAlign pools the student feature map over $m$ into a fixed-size representation, which is spatially pooled and normalized to obtain $\bar{z}_m\in\mathbb{R}^C$. The pooled constraint is
\begin{equation}
\mathcal{L}_{\mathrm{roi}}
=\frac{1}{|\mathcal{P}|}\sum_{m\in\mathcal{P}}
\left(1-\bar{z}_m^\top t_m\right).
\label{eq:dsa_roi}
\end{equation}
The complete Phase-1 objective is
\begin{equation}
\mathcal{L}_{\mathrm{DSA}}=
\mathcal{L}_{\mathrm{dense-InfoNCE}}
+\lambda_a\mathcal{L}_{\mathrm{roi}},
\label{eq:dsa_total}
\end{equation}
where $\lambda_a=0.2$ weights the pooled-proposal constraint. Table~\ref{tab:distillation_ablation} evaluates the contribution of each component.

\subsection{Lightweight Cross-Interaction Head}

With the backbone \(f_S\) frozen after Phase~1, we now train the FPN and detection head in Phase~2. The FPN produces multi-scale features \(\{X_l\}_{l=1}^{L}\), where \(X_l\in\mathbb{R}^{C\times H_l\times W_l}\) is the feature map at pyramid level \(l\).

A conventional FCOS tower repeats dense convolution blocks at every FPN level, so its cost scales with the number and resolution of prediction locations. \lci{} replaces this tower with a compact sequence of three components. In both classification and regression towers,
\begin{equation}
H_l = \mathrm{CIB}\!\left(
\operatorname{GConv}\!\left(\mathrm{CIB}(X_l)\right)
\right),
\label{eq:lci}
\end{equation}
where \(H_l\) is the tower output, each \(\mathrm{CIB}\) is a CI Block (the two blocks use the same structure with separate parameters), and \(\operatorname{GConv}\) is a \(3\times3\) grouped convolution that supplies a low-cost spatial inductive bias. Classification and regression towers share the same topology with separate parameters.

Each CI Block performs three feature transformations. First, a partial convolution (PConv) mixes local neighborhoods on a subset of channels while passing the remaining channels unchanged, following the efficient partial-channel design of FasterNet \cite{chen2023fasternet}. Second, a point-wise FFN exchanges information across channels. Third, the global-context vector interaction is implemented by Subtractive Vector Attention (SVA), which we detail next. Table~\ref{tab:head_ablation} compares this topology with homogeneous grouped-convolution and CI-Block towers.

\subsubsection{Subtractive Vector Attention}

With local and channel interactions handled by PConv and FFN, the CI Block introduces a third branch for global-context vector interaction, implemented by Subtractive Vector Attention (SVA). SVA operates on the feature map produced by the PConv and FFN steps. For an input feature \(X\in\mathbb{R}^{N\times C}\) to a CI Block, let the output after PConv and FFN be \(U\in\mathbb{R}^{N\times C}\), where \(N=HW\) is the number of spatial locations. Inspired by vector attention \cite{zhao2021pointtransformer}, SVA computes a gating value for each location by subtracting a pooled global key from the local query, rather than computing pairwise affinities between all locations. This eliminates the \(O(N^2)\) matrix multiplication of standard attention.

Point-wise projections first produce queries, keys, and values with a reduced channel dimension \(C_m\):
\begin{equation}
Q = W_q (U), \qquad K^{\mathrm{map}} = W_k (U), \qquad V = W_v (U),
\end{equation}
where \(Q,K^{\mathrm{map}},V\in\mathbb{R}^{N\times C_m}\). The key map is then summarized by global average pooling into a single global reference vector:
\begin{equation}
K = \operatorname{GAP}(K^{\mathrm{map}})
= \frac{1}{N}\sum_{r=1}^{N}K^{\mathrm{map}}_r,
\end{equation}

so \(K\in\mathbb{R}^{C_m}\). Pooling the keys provides a unique global reference for all locations and suppresses individual noise in \(K^{\mathrm{map}}\), making the subtractive result \(Q_i-K\) more stable and robust to activation variations.

At location \(i\), the gate is computed as the subtractive difference between the local query and this global reference:
\begin{equation}
G_i = \phi(Q_i - K + b), \qquad b = \frac{1}{9}\sum_{r=1}^{9} p_r,
\end{equation}
where \(p_r\in\mathbb{R}^{C_m}\) is the learned vector for offset \(r\) in the \(3\times3\) window. The bias \(b\) is shared across spatial locations, so the gate varies with the local query \(Q_i\). The function \(\phi\) is a bounded projection (implemented as \(1\times1\) convolution followed by Hardsigmoid) that maps the subtractive difference to a gating value in \([0,1]\), stabilizing the gate under 1-bit training. The gate modulates value vectors from the local \(3\times3\) neighborhood \(\mathcal{N}(i)\):
\begin{equation}
M_i = W_o\sum_{j\in\mathcal{N}(i)}G_i\odot V_j,
\qquad
Y_i = X_i+U_i+\gamma M_i,
\end{equation}
where \(W_o\) maps the attended value back to \(C\) channels, \(\gamma\) is a learnable residual scale initialized to \(0.1\), and \(M_i,Y_i\in\mathbb{R}^{C}\). Note that since \(G_i\) does not depend on \(j\), this modulation is equivalent to \(G_i \odot \sum_{j\in\mathcal{N}(i)} V_j\)—the global context first gates a locally aggregated feature, rather than modulating each neighbor individually. This design keeps the spatial aggregation local while allowing the global context to control its strength. The scale \(\gamma\) lets the block start from the stable local-and-channel path and gradually introduce the global branch.

For $N$ locations, channel width $C$, and reduced width $C_m$, the point-wise input and output projections cost $O(NCC_m)$, the gate projection costs $O(NC_m^2)$, and local value aggregation costs $O(9NC_m)$. The overall SVA cost is therefore linear in spatial size for fixed channel widths.

The subtractive interaction also changes how quantization perturbations enter the computation. If quantization shifts the query and key by the same amount, their difference stays the same. A dot product can change even under this shared shift, because its response depends on the query and key values. The supplement gives the derivation.

\subsection{1-Bit Head and Complexity Accounting}

The 1-bit variant preserves the \lci{} topology and converts the principal Conv/Linear operations in the classification and regression towers to binary form. Following standard practice \cite{courbariaux2016binaryconnect,rastegari2016xnornet}, we use sign-based weight and activation quantization with learnable channel-wise shifts and scales:
\begin{equation}
\hat{a}_c = \operatorname{sign}(a_c + \beta_c),\qquad
\hat{W}^{(o)} = \alpha_o \operatorname{sign}(W^{(o)}),
\label{eq:binary_quant}
\end{equation}
where \(\beta_c\) is a learnable activation shift per input channel and \(\alpha_o\) is a learnable scale per output channel; gradients are estimated via the straight-through estimator.

The binarized operators include PConv, FFN \(1\times1\) convolutions, SVA projections (\(W_q,W_k,W_v,W_o\), and the projection within \(\phi\)), and the middle \(3\times3\) GroupConv. We replace ReLU with RPReLU \cite{liu2020reactnet} for binary training. All prediction layers (classification projection, box regression, and centerness), the backbone, and the FPN remain full precision.

We report full-precision and binary arithmetic separately. The 64-bit packing proxy is
\begin{equation}
\operatorname{OPs@64}
=\operatorname{FLOPs}
+\frac{\operatorname{BOPs}}{64}.
\label{eq:ops64}
\end{equation}

Here, FLOPs count operations executed in full precision, whereas BOPs count operations assigned to binary arithmetic. \(\mathrm{OPs@64}\) approximates the arithmetic cost under ideal 64-bit packing.

For binary dot products, packing signs into words replaces scalar multiply--accumulates with a bitwise XNOR and a population count. Table~\ref{tab:deployment} reports measured latency.

\input{experiments}
\input{discussion}

\vspace{-4pt}
\bibliographystyle{IEEEtran}
\bibliography{references}

\end{document}


\title{Preserving Open-Vocabulary Semantics in Binary Head One-Stage Detectors: Supplementary Material}
\author{Baichen Fan, Chongxi Meng, Zhipeng Wang, and Bin He}
\maketitle
\setcounter{figure}{7}
\setcounter{table}{8}
\setcounter{equation}{11}

\section{Expanded \sva{} Discussion}

SVA uses a single globally pooled key as a reference for every local query. The gate is therefore location-dependent, but it does not require a pairwise interaction between every pair of spatial locations. For a feature map with $N$ locations, input width $C$, and reduced width $C_m$, the point-wise input and output projections, global pooling, gate projection, and local value aggregation have cost
\begin{equation*}
\begin{aligned}
\mathcal{C}_{\mathrm{SVA}}
&=O(NCC_m)+O(NC_m)+O(NC_m^2)+O(9NC_m)\\
&=O(N)
\end{aligned}
\end{equation*}
for fixed channel widths. Standard self-attention requires the same point-wise projections but additionally forms an $N\times N$ affinity matrix, giving the cost
\begin{equation*}
\mathcal{C}_{\mathrm{Attn}}
=O(NCC_m)+O(N^2C_m).
\end{equation*}
The quadratic term is the main difficulty for dense feature maps. A squeeze and excitation (SE) block has lower overhead, approximately
\begin{equation*}
\mathcal{C}_{\mathrm{SE}}=O(NC)+O(C^2/r),
\end{equation*}
where $r$ is the channel reduction ratio. Its low cost comes from global pooling and channel-only gating, but it does not provide the location-dependent query--reference interaction used by SVA. Consistent with this trade-off, the head ablation in the main paper reports 34.1 1-bit AP$_{50}$ for the SE replacement, compared with 35.6 for SVA. We do not make an accuracy claim for a full pairwise-attention replacement because that variant is not included in our controlled ablation.

The subtractive interaction also changes how quantization perturbations enter the computation. Let $\hat Q=Q+E_Q$ and $\hat K=K+E_K$ denote quantized vectors. For the SVA difference, the perturbation before the gate is
\begin{equation*}
\begin{aligned}
(\hat Q-\hat K)-(Q-K) &= E_Q-E_K,\\
\left\|E_Q-E_K\right\|_2
&\leq \left\|E_Q\right\|_2+\left\|E_K\right\|_2 .
\end{aligned}
\end{equation*}
For a pairwise attention score, the corresponding dot-product perturbation is
\begin{equation*}
\hat Q^\top\hat K-Q^\top K
=E_Q^\top K+Q^\top E_K+E_Q^\top E_K,
\end{equation*}
whose magnitude is bounded by
\begin{equation*}
\begin{aligned}
\left|\hat Q^\top\hat K-Q^\top K\right|
&\leq \left\|E_Q\right\|_2\left\|K\right\|_2\\
&\quad+\left\|Q\right\|_2\left\|E_K\right\|_2
+\left\|E_Q\right\|_2\left\|E_K\right\|_2 .
\end{aligned}
\end{equation*}
Thus, SVA avoids norm-scaled pairwise dot products and softmax while reducing the interactions from $N^2$ to $N$ local gates. This suggests a more favorable quantization path, but does not guarantee lower error for every input distribution or quantizer. We therefore present these expressions as an operation-level analysis, rather than an empirical full-attention comparison.

\begin{figure}[!t]
\centering
\includegraphics[width=\columnwidth]{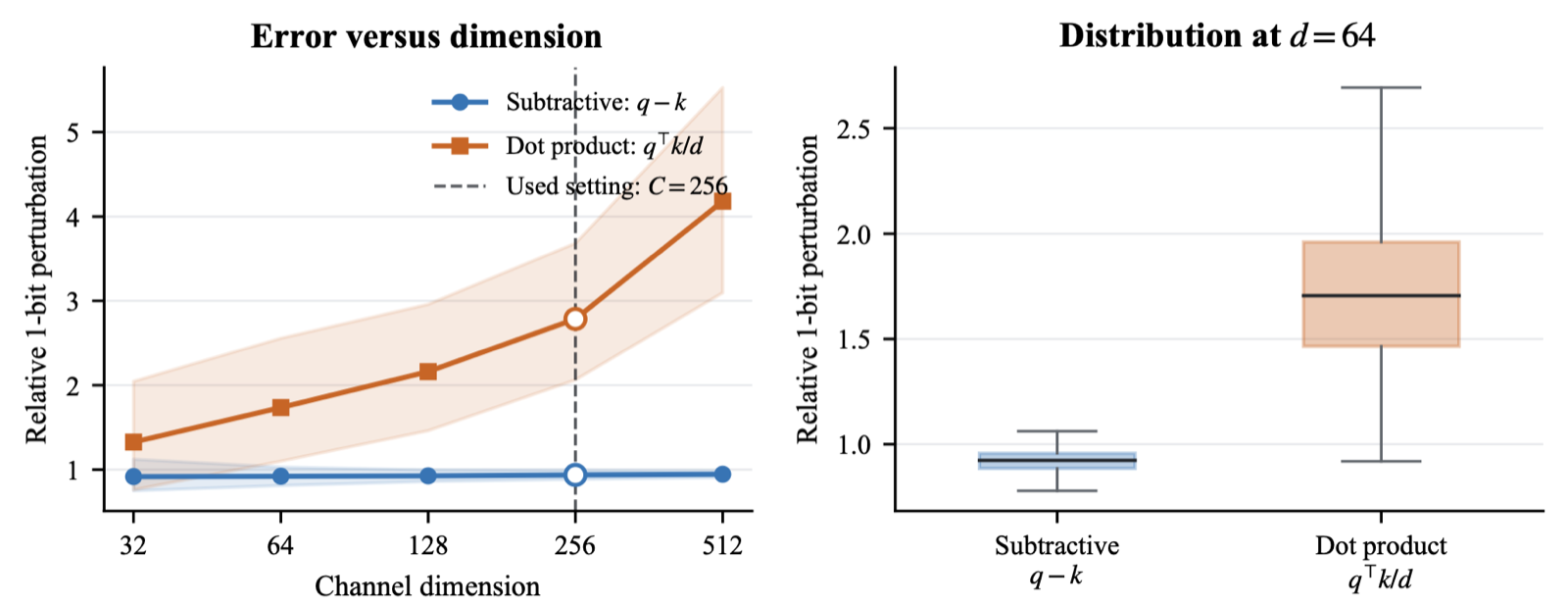}
\caption{Relative 1-bit perturbations of $q-k$ and $q^\top k/d$ on synthetic inputs with matched random projection weights. The left panel shows the means and the 2.5th--97.5th percentile bands as the input width $d$ varies. The dashed line marks the detector's input width $C=256$. The right panel shows the per-trial distributions at $d=64$.}
\label{fig:sva_perturbation}
\end{figure}

Figure~\ref{fig:sva_perturbation} measures how binarizing the same query and key projections changes $q-k$ and the scalar reference $q^\top k/d$. In this experiment, $d$ is the input width and the dimension of $q$ and $k$. For each trial, we compute the RMS error of $q-k$ over channels and locations and the mean absolute error of $q^\top k/d$ over locations. We divide each error by $\operatorname{RMS}(y_{\mathrm{FP}})+10^{-8}$, where $y_{\mathrm{FP}}$ is the corresponding full-precision output.

The left panel sweeps $d$ from 32 to 512 and marks the detector's input width, $C=256$. The perturbation of $q-k$ stays nearly flat over this range, while the perturbation of the dot-product reference grows. At $d=64$, the mean relative perturbations are 0.92 and 1.74, respectively, and the dot-product distribution is wider. This trend is consistent with the value-dependent error terms in the dot product. The main paper compares the trained SVA, SE, and ungated detectors.

\section{Feature-Domain Analysis}

We evaluate the 256-dimensional dense classification feature at the FCOS location assigned to the ground-truth center for all 4,576 novel-class instances in the COCO \texttt{val2017} split. We compare matched full-precision and 1-bit checkpoint pairs for OV-FCOS and for DASH/BiDASH, so that the analysis isolates the change associated with binarizing the detector head. Both heads use DSA. We sample features before projection into the frozen text space.

\begin{figure}[!t]
\centering
\includegraphics[width=\columnwidth]{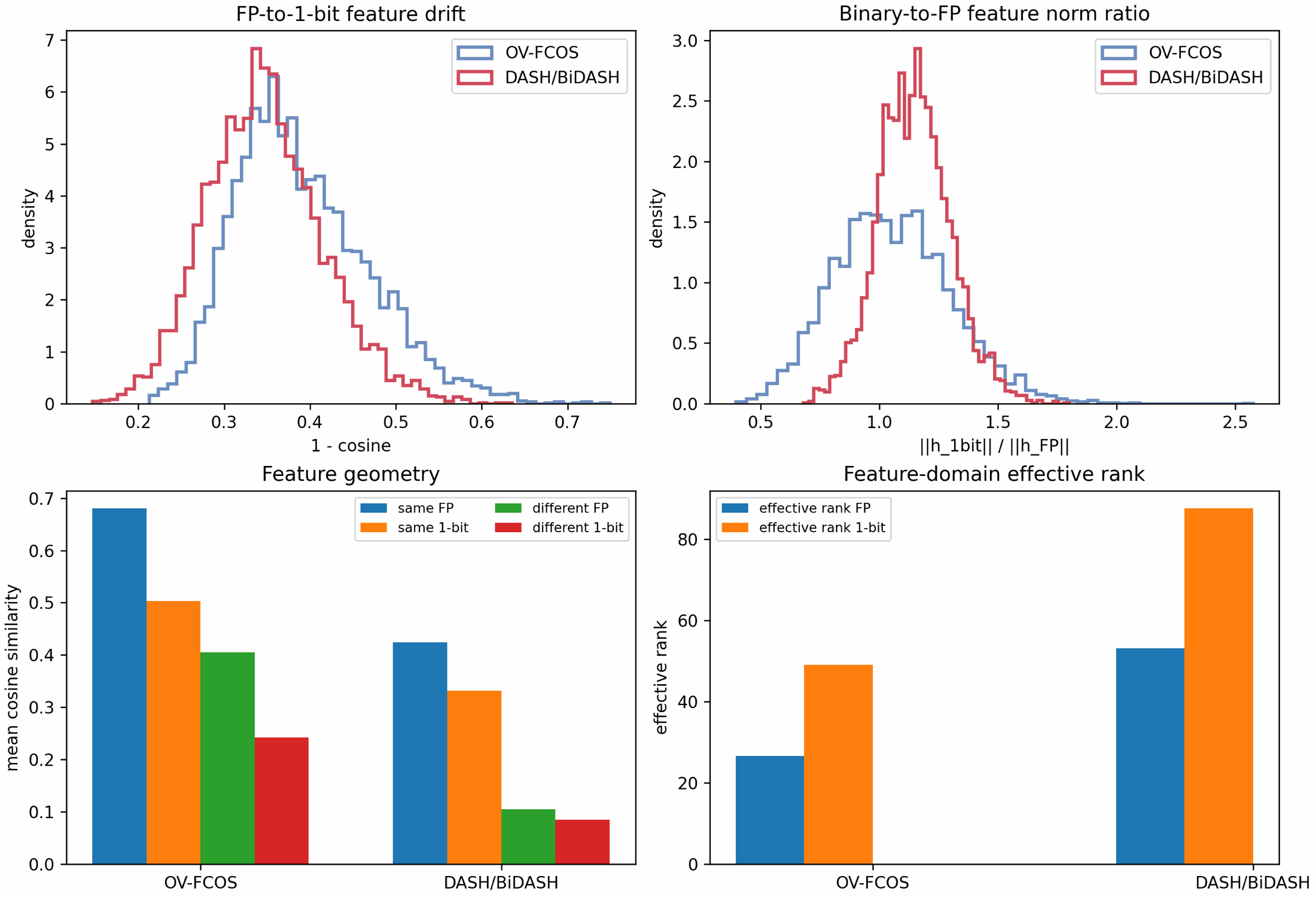}
\caption{Feature-domain statistics for matched full-precision and 1-bit
checkpoint pairs. The dense classification feature is sampled at the
ground-truth FCOS location for 4,576 novel-class instances. The top row reports
FP-to-1-bit angular drift and the binary-to-full-precision norm ratio. The
bottom row reports same-class and different-class cosine geometry and the
effective feature-domain rank.}
\label{fig:supp_feature_domain_comparison}
\end{figure}

Figure~\ref{fig:supp_feature_domain_comparison} summarizes the feature-domain statistics. The FP-to-1-bit drift distribution of DASH/BiDASH is shifted toward smaller values and is narrower than the corresponding OV-FCOS distribution. The norm-ratio distribution is also more concentrated for DASH/BiDASH, whereas OV-FCOS shows a broader spread. For both binary heads, features from the same class remain more similar on average than features from different classes. The effective rank increases after binarization for both OV-FCOS and DASH/BiDASH. The LCI head therefore keeps the dense feature closer to its full-precision counterpart, while class structure survives in both binary heads: same-class features stay more similar than different-class ones, and the effective rank does not collapse.

\begin{figure}[!t]
\centering
\includegraphics[width=\columnwidth]{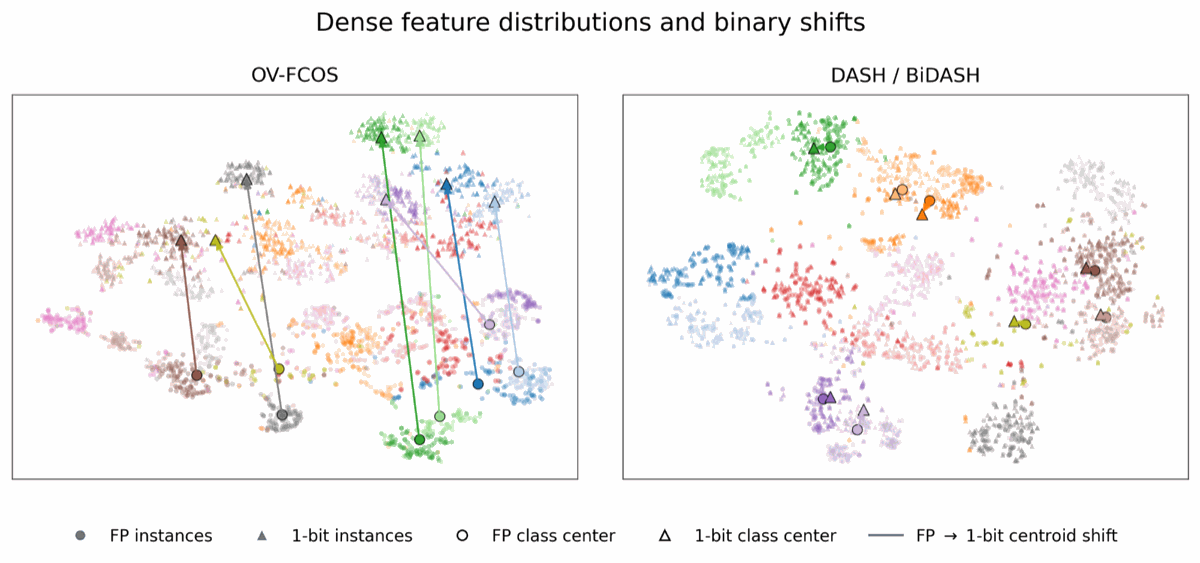}
\caption{Joint t-SNE visualization of paired dense classification features.
Circles and triangles denote full-precision and 1-bit instances,
respectively, with the same color representing the same ground-truth class.
Arrows connect selected class centroids from the full-precision feature to its
1-bit counterpart. Within each panel, the arrows indicate the direction of the shift in embedding coordinates.}
\label{fig:supp_feature_domain_tsne}
\end{figure}

Figure~\ref{fig:supp_feature_domain_tsne} provides a complementary visualization of the paired features. The arrows connect the corresponding class centroids and are included to show the direction of the feature-domain shift. A short centroid arrow does not imply that every instance in that class is stable, and several DASH/BiDASH clusters still contain visible instance-level spread. Since the two panels are embedded independently, their coordinates and absolute arrow lengths should not be compared across panels as metric distances.

\section{Implementation and Additional Results}
\subsection{Per-stage latency}
Table~\ref{tab:latency_stages} reports per-stage eager timings measured on one NVIDIA RTX 4090 at batch size 1 and 640$\times$640 input. Each value is the median of 200 measurements, with synchronized stage boundaries. Head is the detection head alone, Network adds the backbone and FPN, and Post is post-processing; Network plus Post gives the end-to-end latency. The 1-bit rows use GPU-simulated binary operations.

\begin{inlinetable}
\centering
\caption{Per-stage eager latency (ms) on one RTX 4090. Network excludes post-processing; Network plus Post matches the Total column of Table~II in the main text.}
\label{tab:latency_stages}
\scriptsize
\begin{tabular}{l l r r r}
\toprule
Head variant & Precision & Head & Network & Post \\
\midrule
OV-FCOS & FP & 14.00 & 35.53 & 5.04 \\
OV-FCOS & 1-bit & 32.58 & 54.18 & 5.31 \\
GroupConv $\times$3 & FP & 4.70 & 26.20 & 4.98 \\
GroupConv $\times$3 & 1-bit & 6.92 & 28.46 & 4.90 \\
CI-Block $\times$3 & FP & 15.57 & 37.15 & 5.00 \\
CI-Block $\times$3 & 1-bit & 31.46 & 53.06 & 4.98 \\
LCI w/o SVA & FP & 6.78 & 28.39 & 4.89 \\
LCI w/o SVA & 1-bit & 10.71 & 32.36 & 5.00 \\
LCI w/ SE & FP & 9.17 & 30.79 & 4.94 \\
LCI w/ SE & 1-bit & 14.80 & 36.44 & 5.33 \\
LCI (SVA) & FP & 12.26 & 33.93 & 5.33 \\
LCI (SVA) & 1-bit & 22.89 & 44.57 & 5.09 \\
\bottomrule
\end{tabular}
\end{inlinetable}

\subsection{Sensitivity to the distillation thresholds}
The main experiments use $\kappa=0.7$ and $\nu=0.3$. To assess sensitivity, Table~\ref{tab:kappa_nu} varies both thresholds and reports 1-bit novel AP$_{50}$ on COCO \texttt{val2017}. Each cell is the seed-0 result after retraining Phase~1 at that setting, and the default pair lies at the centre of the grid.

\begin{inlinetable}
\centering
\caption{Seed-0 1-bit novel AP$_{50}$ (\%) across the $\kappa$/$\nu$ sweep.}
\label{tab:kappa_nu}
\scriptsize
\begin{tabular}{c ccc}
\toprule
$\kappa \backslash \nu$ & 0.1 & 0.3 & 0.5 \\
\midrule
0.5 & 34.8 & 35.2 & 34.6 \\
0.7 & 35.3 & 35.6 & 35.0 \\
0.9 & 34.9 & 35.1 & 34.2 \\
\bottomrule
\end{tabular}
\end{inlinetable}

\subsection{OV-LVIS post-processing}
For OV-LVIS, FP DASH and BiDASH share a pre-NMS candidate limit of 4000 and an NMS IoU threshold of 0.6. We multiply the VLM cosine scores by $T=100$ and apply softmax over the classes and background. Let $p_{\mathrm{det}}$ and $p_{\mathrm{vlm}}$ be the detector and VLM class probabilities. We fuse them as $p_{\mathrm{det}}^{1-w}p_{\mathrm{vlm}}^w$, using $w=\alpha=0.3$ for base classes and $w=\beta=0.45$ for novel classes. The CLIPSelf ViT-B/16 default configuration lists $\alpha=0.1$, $\beta=0.6$, and $T=50$.

\subsection{Three-Part Training Procedure}
The training protocol is divided into two phases followed by binary
fine-tuning. Phase~1 performs Dense Semantic Alignment distillation on the
student backbone. Phase~2 freezes the distilled backbone and trains the
full-precision FPN and LCI-Head to obtain DASH. Binary fine-tuning then
initializes BiDASH from the DASH checkpoint and binarizes only the specified
head operators.

\begin{algorithm}[!t]
\caption{Phase 1: Dense Semantic Alignment distillation}
\footnotesize
\begin{algorithmic}[1]
\REQUIRE Training images and proposals; frozen EVA02-CLIP crop teacher $f_T$
\REQUIRE $\eta=0.6$, $\kappa=0.7$, $\nu=0.3$, $\tau=0.07$, $\lambda_a=0.2$
\ENSURE Distilled student backbone $f_S$
\STATE Initialize $f_S$ from the CLIP image encoder.
\FOR{each minibatch of images and proposals}
  \STATE Encode every proposal crop $c_m$ with frozen $f_T$ and normalize its target embedding $t_m$.
  \STATE Encode each full image once with $f_S$ to obtain dense feature map $Z=\{z_i\}$.
  \FOR{each proposal $m$ with box $b_m$}
    \STATE Construct centered box $C(b_m)$ by scaling its width and height by $\eta$; assign feature locations inside $C(b_m)$ to $m$.
    \STATE Resolve overlapping assignments in favor of the smaller proposal.
    \STATE Build filtered negatives $\mathcal{N}_m=\{j\ne m\mid t_m^\top t_j<\kappa,\,\operatorname{IoU}(b_m,b_j)<\nu\}$.
    \FOR{each assigned location $i$}
      \STATE Compute dense InfoNCE between $z_i$ and $t_m$ using $\mathcal{N}_m$; use positive cosine loss if $\mathcal{N}_m$ is empty.
    \ENDFOR
    \STATE RoIAlign the student feature map over $b_m$, normalize the pooled feature $\bar z_m$, and compute $1-\bar z_m^\top t_m$.
  \ENDFOR
  \STATE Form $\mathcal{L}_{\mathrm{DSA}}=\mathcal{L}_{\mathrm{dense-InfoNCE}}+\lambda_a\mathcal{L}_{\mathrm{roi}}$.
  \STATE Update only $f_S$; keep $f_T$ frozen.
\ENDFOR
\RETURN $f_S$
\end{algorithmic}
\end{algorithm}
\begin{algorithm}[!t]
\caption{Phase 2: DASH training}
\footnotesize
\begin{algorithmic}[1]
\REQUIRE Frozen distilled backbone $f_S$; training images and detection labels
\ENSURE Full-precision DASH checkpoint
\STATE Freeze $f_S$ and initialize the four-level FPN and full-precision LCI-Head.
\FOR{each training minibatch}
  \STATE Compute pyramid features $\{X_l\}_{l=1}^{L}$ with the FPN.
  \FOR{each pyramid level $l$ and each classification or regression tower}
    \STATE Apply the first CI Block to $X_l$:
    \STATE \textbf{PConv:} split $X_l=[X_l^{p},X_l^{r}]$ along channels; apply $\operatorname{Conv}_{3\times3}$ to $X_l^{p}$ only and concatenate the result with the unchanged bypass $X_l^{r}$ to form $U_l$.
    \STATE \textbf{FFN:} $\begin{aligned}[t] V_l\leftarrow{}&\operatorname{Conv}_{1\times1}^{(2)}\bigl(\operatorname{Act}(\operatorname{Norm}(\\ &\operatorname{Conv}_{1\times1}^{(1)}(U_l)))\bigr).\end{aligned}$
    \STATE \textbf{SVA:} $Y_l^{(1)}\gets\operatorname{SVA}(X_l,V_l)$ (Algorithm~\ref{alg:sva_forward}).
    \STATE Apply a $3\times3$ GroupConv to $Y_l^{(1)}$ independently within each channel group, producing $G_l$.
    \STATE Apply the second CI Block to $G_l$ with the same PConv--FFN--SVA sequence and obtain tower feature $H_l$.
  \ENDFOR
  \STATE Produce classification, box-regression, and centerness predictions from the tower features.
  \STATE Compute the FCOS detection loss and update the FPN and LCI-Head; keep $f_S$ frozen.
\ENDFOR
\RETURN DASH
\end{algorithmic}
\end{algorithm}

Phase~1 processes the full image with the student backbone and uses the frozen
teacher only to provide crop-level targets. The dense loss supervises assigned
locations, whereas the pooled cosine term retains a region-level semantic
constraint. The teacher and crop-based supervision are not used at detector
inference.

The LCI-Head uses the same CI-Block topology for classification and regression,
with separate parameters. In the pseudocode, the channel split, partial
$3\times3$ convolution, and concatenation in the PConv line are one operator,
not separate PConv blocks. The $1\times1$ FFN follows the
convolution--normalization--activation--convolution order. The single
intermediate $3\times3$ GroupConv is applied once between the two CI Blocks and
performs spatial mixing independently within channel groups.

\subsection{Binary Fine-Tuning}
\begin{algorithm}[!t]
\caption{Binary fine-tuning}
\footnotesize
\begin{algorithmic}[1]
\REQUIRE Full-precision DASH checkpoint; training images and detection labels
\ENSURE 1-bit BiDASH checkpoint
\STATE Initialize BiDASH from DASH and preserve the LCI-Head topology.
\STATE Mark PConv, $1\times1$ FFN convolutions, $W_q,W_k,W_v,W_o$, the $1\times1$ projection inside $\phi$, and the middle $3\times3$ GroupConv as binary operators.
\STATE Replace ReLU with RPReLU for binary training.
\STATE Keep the backbone, FPN, normalization, residual arithmetic, and classification, box-regression, and centerness prediction layers full precision.
\FOR{each binary fine-tuning minibatch}
  \STATE Quantize every marked activation with $\hat a_c=\operatorname{sign}(a_c+\beta_c)$.
  \STATE Quantize every marked weight with $\hat W^{(o)}=\alpha_o\operatorname{sign}(W^{(o)})$.
  \STATE Run the forward pass using binary operators for the marked modules and full-precision arithmetic elsewhere.
  \STATE Compute the FCOS detection loss.
  \STATE Backpropagate through the sign functions with the straight-through estimator and update the trainable head parameters, scales, and shifts.
\ENDFOR
\RETURN BiDASH
\end{algorithmic}
\end{algorithm}

\bidash{} therefore preserves the full-precision context around the binarized
head operators. The learnable per-channel weight scales $\alpha_o$ and
activation shifts $\beta_c$ are optimized jointly during fine-tuning, while
the prediction boundaries remain full precision.

\subsection{SVA forward pass}
Algorithm 4 expands the SVA step of the CI Block used in Algorithm 2. The gate depends on the query at the current location and on the global key, so each location has a single gate for its local sum of values.

\begin{algorithm}[!t]
\caption{SVA forward pass}\label{alg:sva_forward}
\footnotesize
\begin{algorithmic}[1]
\REQUIRE Feature map $X$ and post-PConv--FFN feature $U$ with $N$ locations;
local neighborhoods $\mathcal{N}(i)$; reduced width $C_m$
\ENSURE Output feature map $Y$
\STATE $Q\leftarrow W_q(U)$, $K^{\mathrm{map}}\leftarrow W_k(U)$, and
$V\leftarrow W_v(U)$.
\STATE Pool the key map:
$K\leftarrow N^{-1}\sum_{r=1}^{N}K^{\mathrm{map}}_r$.
\STATE Average the nine learned offset vectors to obtain the shared bias $b\leftarrow\frac{1}{9}\sum_{r=1}^{9}p_r$.
\FOR{each location $i$}
  \STATE Compute the subtractive query-reference vector
  $D_i\leftarrow Q_i-K+b$.
  \STATE Compute the location gate $G_i\leftarrow\phi(D_i)$.
  \STATE Aggregate values in the local $3\times3$ neighborhood:
  $V_i^{\mathrm{local}}\leftarrow\sum_{j\in\mathcal{N}(i)}V_j$.
  \STATE Modulate and project the local aggregate:
  $M_i\leftarrow W_o(G_i\odot V_i^{\mathrm{local}})$.
  \STATE Add the residual output:
  $Y_i\leftarrow X_i+U_i+\gamma M_i$.
\ENDFOR
\RETURN $Y$
\end{algorithmic}
\end{algorithm}

%% file: preamble.tex
\usepackage{graphicx,adjustbox}
\usepackage{amsmath,amssymb,booktabs,multirow,algorithm,algorithmic,cite,url}
\usepackage[table]{xcolor}

\usepackage{etoolbox}
\newcommand{\lci}{LCI-Head}
\newcommand{\dsa}{DSA}
\newcommand{\dash}{DASH}
\newcommand{\bidash}{BiDASH}
\newcommand{\ops}{OPs@64}

\usepackage[hidelinks,bookmarksnumbered]{hyperref}

\hypersetup{pdfauthor={Baichen Fan, Chongxi Meng, Zhipeng Wang, Bin He}}

%% file: experiments.tex
\section{Experiments}

\subsection{Experimental Setup}

\paragraph{Datasets and Metrics.}

We evaluate on the OV-COCO protocol derived from COCO \cite{lin2014coco} with the standard 48/17 base/novel class split. We report base, novel, and all-class AP$_{50}$, with novel AP$_{50}$ as the primary metric. For semantic ranking analysis, we use R@5 (recall at top-5) and Spearman correlation on 4,576 novel instances, evaluating both dense (FCOS-center) and pooled (RoIAlign) readouts. On OV-LVIS \cite{gupta2019lvis}, we report box AP on the rare categories (box AP$_r$). We evaluate CLIPSelf, DASH, and BiDASH with ViT-B/16.

\paragraph{Implementation Details.}

We use ViT-B/16 as the backbone for all controlled comparisons. For OV-COCO, we train on 4 NVIDIA H800 GPUs using the AdamW optimizer with weight decay 0.1. Training proceeds in two phases: Phase 1 performs DSA distillation for 6 epochs with batch size 8; Phase 2 trains the detection head for 3 epochs with batch size 16 and learning rate $1\times10^{-4}$. For \bidash{}, we initialize from a pre-trained \dash{} checkpoint and train for 5 epochs with batch size 8 and learning rate $1\times10^{-4}$. The matched OV-FCOS baseline adds a visual--language classification branch to the MMDetection FCOS head. Within each controlled head comparison, it shares the backbone checkpoint, the FPN configuration, the frozen text embeddings, and post-processing with DASH. Post-processing on OV-COCO uses $\alpha=0.1$, $\beta=0.75$, and NMS IoU threshold $0.4$.

\subsection{Accuracy and Complexity}

\begin{table*}[!t]
\vspace{-18pt}
\centering
\caption{Accuracy--Complexity Comparison on OV-COCO with ViT-B/16. Parenthesized AP$_{50}$ Values Denote the Drop from the Corresponding FP Model}
\label{tab:combined_complexity}
\footnotesize
\begin{tabular}{@{}l c c rr rrrr@{}}
\toprule
& & AP$_{50}$ $\uparrow$ & \multicolumn{2}{c}{Full model} & \multicolumn{4}{c}{Head complexity} \\
\cmidrule(lr){4-5}\cmidrule(l){6-9}
Method & Head & Novel ($\Delta_{\mathrm{FP}}$)
& Params (M) & OPs@64 (G) & Param. (M) & FLOPs (G) & BOPs (G) & OPs (G) \\
\midrule
F-ViT (CLIPSelf) & FP & \textbf{37.6} & 107.3 & 348.2 & 10.8 & 163.3 & -- & 163.3 \\
\midrule

OV-FCOS (DSA) & FP & 34.5 & 101.5 & 351.7 & 4.9 & 166.8 & -- & 166.8 \\
OV-FCOS (DSA) & 1-bit$^{*}$ & 32.1 {\scriptsize($-2.4$)} & 101.4 & 193.7 & 4.9 & 6.0 & 160.43 & 8.5 \\
\midrule

DASH (CLIPSelf) & FP & 35.4 & 97.6 & 224.5 & 1.1 & 39.6 & -- & 39.6 \\
BiDASH (CLIPSelf) & 1-bit$^{*}$ & 33.0 {\scriptsize($-2.4$)} & 97.6 & 191.6 & 1.1 & 6.0 & 33.56 & 6.5 \\
\midrule

\rowcolor{gray!15}
\textbf{DASH (DSA)} & FP & 36.5 & 97.6 & 224.5 & 1.1 & 39.6 & -- & 39.6 \\
\rowcolor{gray!15}
\textbf{BiDASH (DSA)} & 1-bit$^{*}$ & \textbf{35.6 {\scriptsize($-0.9$)}} & 97.6 & 191.6 & 1.1 & 6.0 & 33.56 & 6.5 \\
\bottomrule
\end{tabular}
\par\smallskip
\parbox{\textwidth}{\footnotesize OPs@64 is a theoretical bit-packing proxy, not a measured speedup; Table~\ref{tab:deployment} reports measured latency.}
\vspace{-12pt}
\end{table*}
Table~\ref{tab:combined_complexity} presents the controlled comparison on ViT-B/16. Under DSA supervision, \bidash{} achieves 35.6 novel AP$_{50}$, outperforming the matched 1-bit OV-FCOS baseline by 3.5 points. DSA also reduces the FP-to-1-bit degradation from 2.4 to 0.9 AP compared with CLIPSelf supervision. Relative to the full-precision two-stage F-ViT (CLIPSelf), \bidash{} remains only 2.0 AP lower while using 9.0\% fewer parameters and 45.0\% fewer OPs@64. The head storage drops from 41\,MB for F-ViT to 4.3\,MB for \dash{} and 0.8\,MB for \bidash{}, while the full model goes from 409\,MB to 373\,MB and 369\,MB.

FP \lci{} reduces the head parameters from 4.9M to 1.1M and the head FLOPs from 166.8G to 39.6G relative to OV-FCOS. After binarization, it reduces BOPs by 79.1\% and head OPs@64 by 23.5\%, even though both heads retain the same 6.0G of floating-point operations. Although OV-FCOS has higher binary coverage (96.4\% vs.\ 84.9\%), its repeated convolutional towers execute 4.8$\times$ more BOPs, showing that coverage alone does not characterize binary efficiency.

\lci{} and DSA together constitute \dash{}, whose 1-bit variant \bidash{} achieves the best control accuracy-efficiency tradeoff among the compared single-stage detectors.

\subsection{Deployment Latency}

Table~\ref{tab:deployment} reports measured latency on an RTX 4090 and on a Samsung Galaxy S10e (Exynos 9820). GPU runs use batch size 1 and $640\times640$ input, with binary operators simulated in PyTorch. ARM runs use one big CPU core, one thread, and a 640-pixel input, with binary operators bit-packed through Larq Compute Engine. All ARM runs share an FP32 backbone and FPN.

\begin{table}[!t]
\vspace{-5pt}
\centering
\caption{Inference Latency (ms) with ViT-B/16}
\label{tab:deployment}
\footnotesize
\begin{tabular}{@{}l c rr rr@{}}
\toprule
& & \multicolumn{2}{c}{RTX 4090} & \multicolumn{2}{c}{ARM} \\
\cmidrule(lr){3-4}\cmidrule(l){5-6}
Detector & Head & Head & Total & Head & Total \\
\midrule
F-ViT (two-stage) & FP & 11.16 & 58.75 & 9434.0 & 33000.2 \\
\midrule
OV-FCOS & FP & 14.00 & 40.57 & 7683.8 & 20727 \\
OV-FCOS & 1-bit$^{*}$ & 32.58 & 59.49 & 881.1 & 14621 \\
\midrule
\rowcolor{gray!15}
\textbf{DASH} & FP & 12.26 & 39.26 & 2125.3 & 14827 \\
DASH & INT8 & -- & -- & 718 & 13922 \\
\rowcolor{gray!15}
\textbf{BiDASH} & 1-bit$^{*}$ & 22.89 & 49.66 & \textbf{556} & \textbf{13756} \\
\bottomrule
\end{tabular}
\par\smallskip
\parbox{\columnwidth}{\footnotesize$^{*}$Binary operators are simulated in PyTorch on GPU and bit-packed through Larq Compute Engine on ARM.}
\vspace{-12pt}
\end{table}
On GPU, FP DASH is $1.50\times$ faster than the two-stage F-ViT end to end, at 39.26 ms against 58.75 ms, even though its head is slightly slower, at 12.26 ms against 11.16 ms. The one-stage design avoids the proposal pipeline, which decodes and filters candidates and extracts RoI features for up to 1,000 proposals, whereas a dense detector only decodes boxes and applies NMS. The simulated 1-bit operators are slower than FP on this GPU, because PyTorch adds overhead without the packing that a deployment kernel provides.

On ARM, where the binary operators are actually bit-packed, the LCI head runs in 2125.3 ms at FP and 556 ms at 1 bit, against 7683.8 ms and 881.1 ms for the FCOS head. Binarization therefore speeds up the LCI head by $3.82\times$ and the FCOS head by $8.72\times$, and at 1 bit the LCI head is $1.58\times$ faster than the FCOS head. The bit-packed head is also faster than a full-integer INT8 head of the same architecture, at 556 ms against 718 ms. Under the same OV-COCO evaluation protocol, the INT8 DASH head achieves 36.3 novel AP$_{50}$, compared with 35.6 for \bidash{}.

End to end, DASH is $1.50\times$ faster than F-ViT on GPU and $2.23\times$ faster on ARM, and BiDASH remains $1.18\times$ and $2.40\times$ faster despite binarizing its head. Head binarization alone contributes less, because the FP32 backbone and FPN dominate the remaining time: the binary head occupies about 4\% of the 13756 ms total on ARM, giving $1.08\times$ over FP DASH.

\subsection{Comparison with State-of-the-Art}

\begin{table}[t]
\vspace{-5pt}
\centering
\caption{Comparison with Published Methods on OV-COCO under the Standard 48/17 Split}
\label{tab:ovcoco_benchmark}
\footnotesize
\begin{tabular}{@{}lccc@{}}
\toprule
Method & Supervision & Backbone & Novel AP$_{50}$ $\uparrow$ \\
\midrule
\multicolumn{4}{@{}l}{\textit{Proposal-based two-stage}} \\
ViLD~\cite{gu2022vild} & CLIP & RN50 & 27.6 \\
Detic~\cite{zhou2022detic} & IN21K+CC3M & RN50 & 27.8 \\
RegionCLIP~\cite{zhong2022regionclip} & CC3M+COCO-Cap. & RN50 & 31.4 \\
TLDet~\cite{liang2026tldet} & CLIP & RN50 & 36.1 \\
CLIPSelf~\cite{wu2024clipself} & CLIP & ViT-B/16 & 37.6 \\
CLIPSelf~\cite{wu2024clipself} & CLIP & ViT-L/14 & \textbf{44.3} \\
\midrule
\multicolumn{4}{@{}l}{\textit{Query-based end-to-end}} \\
OV-DETR~\cite{zang2022ovdetr} & Pseudo ann. & RN50 & 29.4 \\
CORA$^{+}$~\cite{wu2023cora} & COCO-Cap. & RN50$\times$4 & 43.1 \\
OV-DQUO~\cite{wang2025ovdquo} & CLIP & RN50 & 39.2 \\
DeCo-DETR~\cite{wang2026deco} & CLIP & RN50 & 41.3 \\
OV-DQUO~\cite{wang2025ovdquo} & CLIP & RN50$\times$4 & 45.6 \\
CCKT-Det$^{++}$~\cite{zhang2025cyclic} & CLIP & Swin-B & \textbf{46.0} \\
\midrule
\multicolumn{4}{@{}l}{\textit{Dense one-stage}} \\
\dash{} (FP) & CLIP & ViT-B/16 & 36.5 \\
\textbf{\bidash{} (1-bit)} & CLIP & ViT-B/16 & \textbf{35.6} \\
\dash{} (FP) & CLIP & ViT-L/14 & \textbf{40.6} \\
\textbf{\bidash{} (1-bit)} & CLIP & ViT-L/14 & \textbf{37.9} \\
\bottomrule
\end{tabular}
\vspace{-10pt}
\end{table}
Table~\ref{tab:ovcoco_benchmark} situates \dash{} and \bidash{} among published OVOD methods. Unlike the compared methods, which operate in full precision, \bidash{} uses 1-bit weights and activations in the principal operations of its detection head. With ViT-B/16, \bidash{} achieves 35.6 novel AP$_{50}$, approaching the full-precision TLDet result of 36.1 and remaining only 2.0 points below the two-stage CLIPSelf detector with the same backbone. It also outperforms several established full-precision methods, including ViLD, Detic, RegionCLIP, and OV-DETR. Scaling from ViT-B/16 to ViT-L/14 further improves \dash{} from 36.5 to 40.6 AP$_{50}$ and \bidash{} from 35.6 to 37.9 AP$_{50}$, showing that both variants benefit from a stronger visual backbone. These results demonstrate that \bidash{} maintains strong novel-category recognition across backbone scales despite binarizing the principal head operations. The ViT-L/14 experiments reuse the B/16 hyperparameters.

\begin{figure}[!t]
\vspace{-15pt}
\centering
\includegraphics[width=0.80\columnwidth]{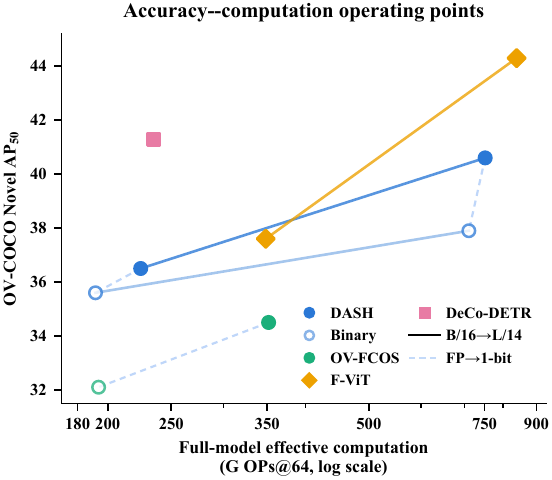}
\caption{Accuracy--computation operating points on OV-COCO under the \ops{} proxy. Solid lines connect B/16 and L/14 variants, dashed lines connect FP and 1-bit heads.}
\vspace{-5pt}
\label{fig:pareto}
\end{figure}

Figure~\ref{fig:pareto} visualizes the accuracy--computation tradeoff for various methods, further highlighting the efficiency of our single-stage approach. Furthermore, we include DeCo-DETR, a lightweight end-to-end method, as a reference. Notably, our DASH, even with a ViT-B/16 backbone, achieves slightly lower full-model computation than DeCo-DETR with an RN50 backbone, which demonstrates the inherent efficiency of our design.

\begin{table}[!t]
\centering
\caption{Rare-Category Bounding-Box AP on OV-LVIS}
\label{tab:lvis}
\footnotesize
\begin{tabular}{llr}
\toprule
Model & Backbone & Box AP$_r$ \\
\midrule
\multicolumn{3}{l}{\textit{Published results}} \\
ViLD~\cite{gu2022vild} & RN50 & 16.3 \\
CCKT-Det$^{++}$~\cite{zhang2025cyclic} & RN50 & 18.2 \\
CORA~\cite{wu2023cora} & RN50$\times$4 & 22.2 \\
OV-DQUO~\cite{wang2025ovdquo} & ViT-B/16 & 29.7 \\
\midrule
\multicolumn{3}{l}{\textit{Evaluated in this work}} \\
CLIPSelf & ViT-B/16 & 25.8 \\
DASH (COCO-distilled backbone) & ViT-B/16 & 19.2 \\
DASH (FP head) & ViT-B/16 & 19.9 \\
BiDASH (1-bit head) & ViT-B/16 & 16.6 \\
\bottomrule
\end{tabular}
\vspace{-5pt}
\end{table}
Table~\ref{tab:lvis} includes published detectors that report box AP$_r$. In our ViT-B/16 evaluation, CLIPSelf reaches 25.8 box AP$_r$, and FP DASH reaches 19.9. Binarizing the DASH head brings this to 16.6, or 83.4\% of its FP score. FP DASH and BiDASH use identical post-processing, so the difference measures the head alone. This is a larger drop than the 0.9 points on OV-COCO; LVIS rare-category box AP averages over IoU thresholds, whereas COCO novel AP$_{50}$ is measured at IoU 0.5 alone. A backbone distilled on OV-COCO and used directly for LVIS detection reaches 19.2, close to the 19.9 obtained with a LVIS-distilled backbone, so the dense alignment learned on COCO transfers to a larger vocabulary without retraining Phase 1. The supplement gives the post-processing settings for each detector family.

\subsection{Contributions of the Head and Distillation Objective}

\subsubsection{Head Architecture}

\begin{table}[!t]
\centering
\caption{Head Architecture Ablation on OV-COCO ViT-B/16. All Variants Use a DSA-Distilled Backbone. Params and GFLOPs Refer to the FP Head}
\label{tab:head_ablation}
\footnotesize
\resizebox{0.9\columnwidth}{!}{%
\begin{tabular}{@{}l rr rr rr@{}}
\toprule
& \multicolumn{2}{c}{Novel AP$_{50}$} & \multicolumn{2}{c}{Complexity} & \multicolumn{2}{c}{Latency (ms)} \\
\cmidrule(lr){2-3}\cmidrule(lr){4-5}\cmidrule(l){6-7}
Head variant & FP & 1-bit & Params & GFLOPs & FP & 1-bit \\
\midrule
OV-FCOS & 34.5 & 32.1 & 4.9M & 166.8G & 14.00 & 32.58 \\
GroupConv $\times$3 & 35.0 & 32.8 & 0.3M & 9.8G & 4.70 & 6.92 \\
CI-Block $\times$3 & 35.2 & 33.6 & 1.6M & 54.6G & 15.57 & 31.46 \\
\midrule
\lci{} (Ours) & \textbf{36.5} & \textbf{35.6} & 1.1M & 39.7G & 12.26 & 22.89 \\
\lci{} w/ SE & 35.5 & 34.1 & 1.0M & 30.2G & 9.17 & 14.80 \\
\lci{} w/o SVA & 35.4 & 33.8 & 0.9M & 30.2G & 6.78 & 10.71 \\
\bottomrule
\end{tabular}}
\vspace{-5pt}
\end{table}
Table~\ref{tab:head_ablation} ablates the head design. GroupConv $\times$3 is the most efficient baseline but achieves only 32.8 1-bit AP. CI-Block $\times$3 improves to 33.6 at significantly higher cost. Our \lci{} reaches 35.6 1-bit AP with moderate compute (39.7G GFLOPs), outperforming CI-Block $\times$3 by 2.0 points while using 27.3\% fewer GFLOPs—demonstrating that the heterogeneous CI-G-CI design is more effective than homogeneous stacking. Moreover, \lci{} suffers the smallest FP-to-1-bit degradation among all variants (0.9 points), indicating superior robustness to binarization.

SVA is the key contributor to this robustness. Removing SVA drops 1-bit AP to 33.8; replacing it with SE-style global gating yields 34.1. Full \lci{} reaches 35.6, improving over SE by 1.5 points and over removal by 1.8 points. These gains support the interpretation that the subtractive query-reference interaction provides semantic value beyond simple global pooling and remains effective under binarization. The grouped-convolution tower is the cheapest design at FP, at 4.70 ms against 12.26 ms for LCI, but it scores 2.9 points below LCI at 1 bit.

\subsubsection{Dense Alignment}

Table~\ref{tab:distillation_ablation} validates the DSA components. With the LCI head fixed, dense InfoNCE achieves 35.0 novel AP$_{50}$ after binarization, compared with 33.0 for pooled cosine. Combining both objectives raises this to 35.6 1-bit AP and 36.5 FP AP. Dense InfoNCE supervises assigned locations individually, while the pooled cosine term keeps a region-level constraint, so the two objectives act on different features of the same proposal. The complementary nature of the two supervision signals—dense InfoNCE for location-wise semantics and pooled cosine for region-level stability—is key to DSA's effectiveness.

\begin{table}[t]
\vspace{-15pt}
\centering
\caption{Distillation Ablation on OV-COCO}
\label{tab:distillation_ablation}
\footnotesize
\begin{tabular}{@{}l ccc@{}}
\toprule
\multirow{2}{*}{Distillation} & \multicolumn{3}{c}{AP$_{50}$} \\
\cmidrule(l){2-4}
& FP Base & FP Novel & 1-bit Novel \\
\midrule
Pooled cosine only & 46.6 & 35.4 & 33.0 \\
Dense InfoNCE only & 44.7 & 36.2 & 35.0 \\
DSA (Ours) & \textbf{47.1} & \textbf{36.5} & \textbf{35.6} \\
\bottomrule
\end{tabular}
\vspace{-5pt}
\end{table}
\begin{table}[!t]
\centering
\caption{Novel AP$_{50}$ on OV-COCO under Matched Changes of Head and Supervision}
\label{tab:factorial}
\footnotesize
\begin{tabular}{lcc}
\toprule
Distillation & OV-FCOS & LCI-Head \\
\midrule
Pooled cosine & $33.6\rightarrow28.9$ (4.7) & $35.4\rightarrow33.0$ (2.4) \\
DSA & $34.5\rightarrow32.1$ (2.4) & $36.5\rightarrow35.6$ (0.9) \\
\bottomrule
\end{tabular}
\vspace{-5pt}
\end{table}
Table~\ref{tab:factorial} varies the distillation objective and the head architecture independently. Under pooled supervision, replacing FCOS with LCI gains 1.8 points at FP and 4.1 at 1 bit. Under DSA, the same replacement gains 2.0 and 3.5 points. Reading down each column, DSA improves the binary FCOS head by 3.2 points and the binary LCI head by 2.6 points. The loss from binarization falls from 4.7 points to 2.4 when either the head or the supervision changes, and to 0.9 when both do, so fine-grained location-wise alignment contributes on its own and is complementary to a compact head.

\subsection{From Dense Features to Novel-Class Rankings}

\subsubsection{Backbone representations before head training}

We use the mean accuracy (mAcc) of classifying region boxes annotated in COCO's \texttt{val2017} split as the evaluation metric. Table~\ref{tab:readouts} reports mAcc for a frozen EVA02-CLIP teacher and for three distillation objectives. We report Top-1 and Top-5 accuracy separately for thing and stuff categories under crop, RoI/box, and mask-pooled readouts. The crop readout encodes each region as a separate image. The other two extract features from a single full-image encoding, pooling either over the box or within its annotated mask.

\begin{table}[!t]
\vspace{-18pt}
\centering
\caption{mAcc (\%) of Region Representations from the EVA02-CLIP Teacher and Three Distillation Objectives}
\label{tab:readouts}
\footnotesize
\resizebox{0.9\columnwidth}{!}{%
\begin{tabular}{ll|cc|cc}
\toprule
\multirow{2}{*}{Teacher / objective} & \multirow{2}{*}{Readout}
& \multicolumn{2}{c|}{Thing} & \multicolumn{2}{c}{Stuff} \\
\cline{3-6}
& & Top-1 & Top-5 & Top-1 & Top-5 \\
\midrule
\multirow{3}{*}{EVA02-CLIP (teacher)}
& Crops & 68.4 & 86.4 & 22.9 & 57.4 \\
& RoI/box & 18.2 & 33.2 & 13.7 & 36.8 \\
& Mask pool & 20.6 & 36.5 & 18.3 & 43.4 \\
\midrule
\multirow{3}{*}{CLIPSelf (pooled-cosine)}
& Crops & 8.1 & 16.9 & 11.2 & 28.3 \\
& RoI/box & 74.0 & 92.5 & 24.0 & 64.1 \\
& Mask pool & 76.3 & 92.8 & 36.8 & 75.0 \\
\midrule
\multirow{3}{*}{Dense InfoNCE only}
& Crops & 31.7 & 50.3 & 17.7 & 44.3 \\
& RoI/box & 67.8 & 87.0 & 28.0 & 67.3 \\
& Mask pool & 69.8 & 87.5 & 39.3 & 75.9 \\
\midrule
\multirow{3}{*}{DSA}
& Crops & 28.3 & 45.4 & 17.7 & 43.7 \\
& RoI/box & 68.4 & 88.0 & 27.8 & 68.1 \\
& Mask pool & 70.6 & 88.8 & 39.9 & 77.2 \\
\bottomrule
\end{tabular}}
\vspace{-5pt}
\end{table}
For things, pooled-cosine training gives the highest box-pooled top-1 accuracy, 74.0\%, and the lowest crop accuracy, 8.1\%. Dense InfoNCE raises crop accuracy to 31.7\%. Adding the pooled term back gives up some crop accuracy, to 28.3\%, and recovers part of the box-pooled accuracy, from 67.8\% to 68.4\%. The effect also depends on the region type. For stuff, DSA improves on pooled-cosine training across all three top-1 readouts. Dense supervision therefore changes what the backbone encodes before any head is trained, and the crop readout is where the difference is largest. The same detector detects better with it: in Table~\ref{tab:combined_complexity}, DASH reaches 36.5 novel AP$_{50}$ with a DSA backbone against 35.4 with a pooled-cosine backbone, and binarization costs 0.9 points instead of 2.4. A one-stage head reads semantics from individual locations rather than from a pooled region, so location-wise alignment is what it needs.

\subsubsection{Class rankings on novel-category instances}

We now fix the LCI architecture and change the distillation objective. We evaluate two readouts. For the dense readout, we use the classification feature at the FCOS location assigned to the ground-truth center. For the pooled readout, we apply RoIAlign to the classification feature map over the ground-truth box and normalize the pooled feature. Both readouts rank all 65 foreground classes (48 base and 17 novel) by cosine similarity between the projected head feature and the frozen text embeddings, before fusion with VLM scores. The RoIAlign readout uses the same DSA checkpoints.

\begin{figure}[!t]
\vspace{-17pt}
\centering
\includegraphics[width=0.78\columnwidth]{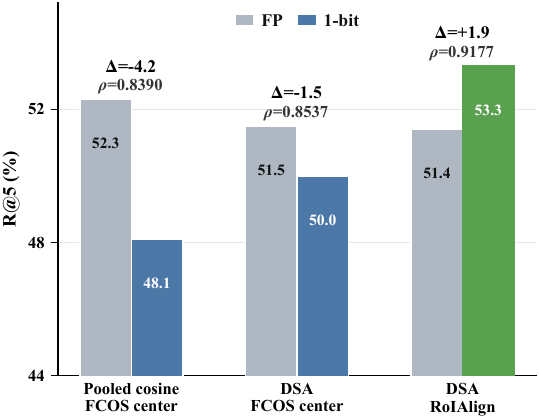}
\caption{Dense semantic ranking preservation under head binarization. Bars show FP-to-binary R@5 change; annotations report Spearman correlation.}
\vspace{-10pt}
\label{fig:semantic_diagnostic}
\end{figure}

Figure~\ref{fig:semantic_diagnostic} evaluates ranking robustness. DSA significantly mitigates binarization-induced degradation: the R@5 drop decreases from 4.2 to 1.5 points, while Spearman correlation improves from 0.8390 to 0.8537. Although DSA has slightly lower FP R@5 (51.5 vs. 52.3), its binary R@5 is 1.9 points higher (50.0 vs. 48.1), confirming effective semantic preservation under 1-bit precision. Of the instances whose class already ranks in the FP top five, 84.2\% remain there at the dense center after binarization, against 90.9\% for the pooled readout.

RoIAlign pooling over the classification features yields a $+1.9$ R@5 change and $0.9177$ Spearman correlation, indicating that pooled semantics are more stable than dense readouts. This suggests the remaining FP-to-binary sensitivity lies in the dense prediction interface, which DSA narrows but does not fully eliminate. Pooled evaluation is therefore the easier setting, and it is not the one a one-stage detector uses at inference.

\subsection{Visualization and Analysis}

\subsubsection{Qualitative Results}

\begin{figure*}[!t]
\vspace{-20pt}
\centering
\includegraphics[width=0.93\textwidth]{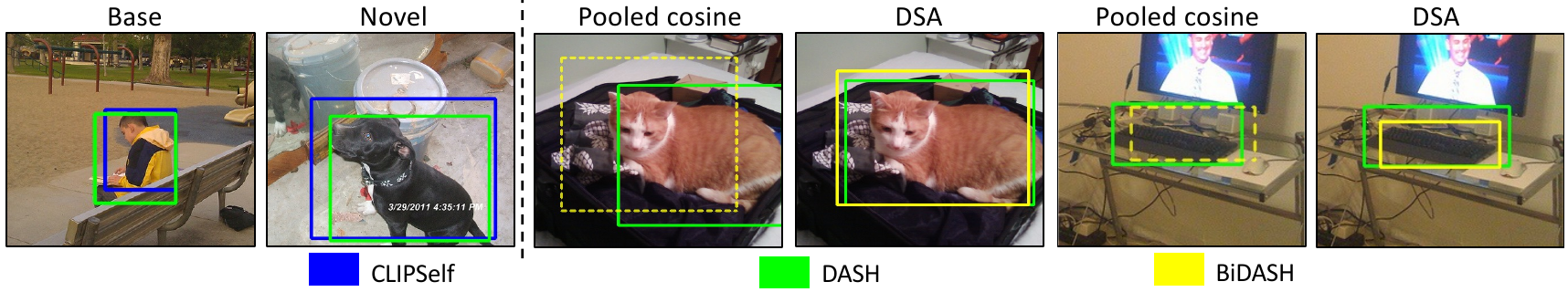}
\caption{Qualitative results on COCO. \textit{Left:} DASH follows object boundaries more closely than CLIPSelf. \textit{Right:} BiDASH fails under pooled cosine distillation (dashed) but stays accurate with DSA (solid).}
\vspace{-15pt}
\label{fig:visualization}
\end{figure*}

Figure~\ref{fig:visualization} compares localization and binary robustness on OV-COCO. On the left, although CLIPSelf (blue) achieves higher overall AP, it under-covers the base-class person and produces an overly loose box for the novel-class dog. DASH (green) better follows the object boundaries, reflecting improved dense location semantics. On the right, each pair compares DASH (green) and BiDASH (yellow) under the indicated distillation strategy. With pooled cosine, binarization shifts the boxes and includes excessive background, causing failed detections (dashed; IoU$_{\mathrm{GT}}<0.5$). DSA instead preserves accurate localization for both the cat and the small keyboard, showing stronger semantic localization and robustness to binarization.

\begin{figure}[!t]
\centering
\includegraphics[width=0.95\columnwidth]{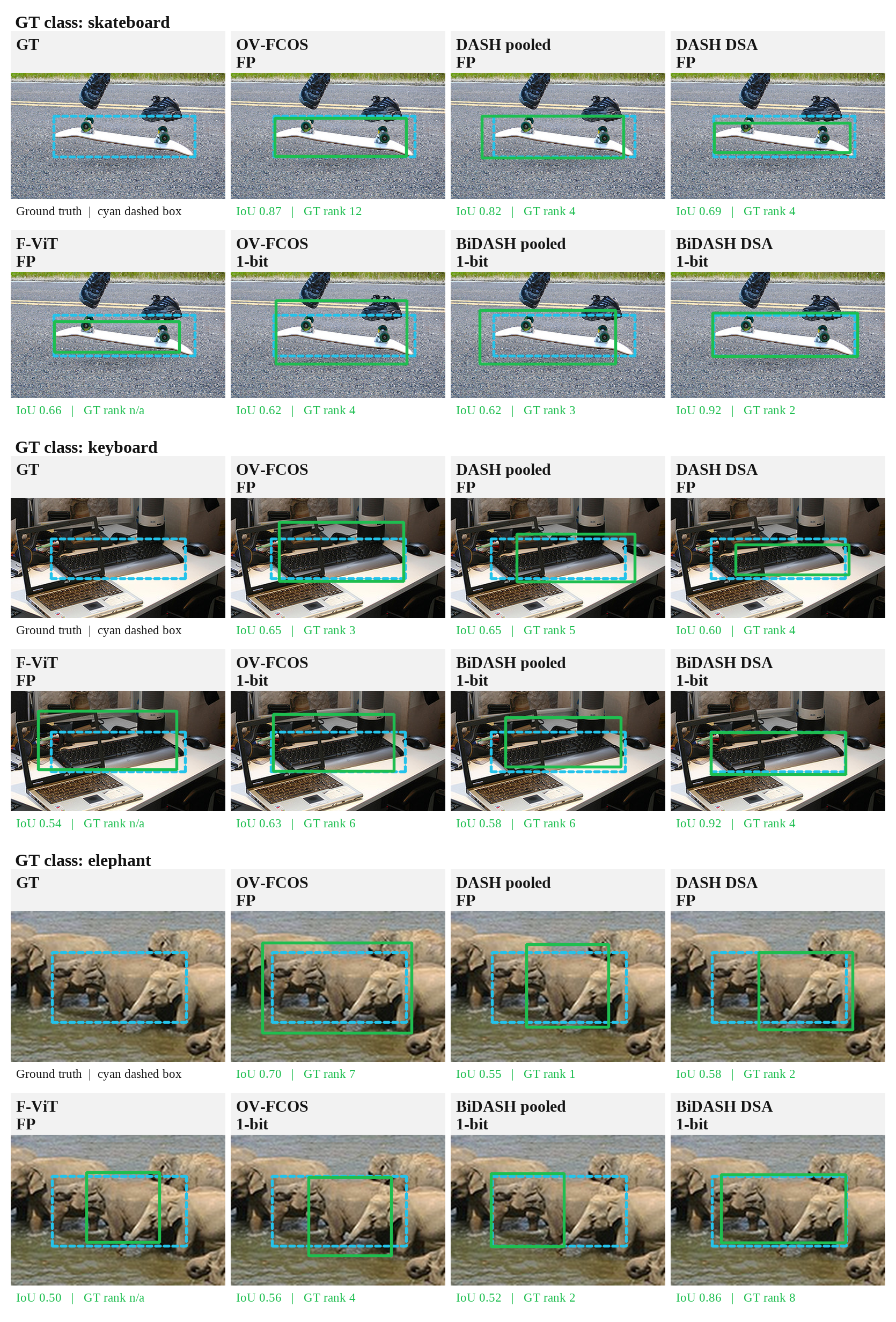}
\caption{Representative novel-class detections. Each column pairs a full-precision model (top) with its 1-bit counterpart (bottom). Cyan dashed, green solid, and red dashed boxes mark the ground truth, a matched detection, and an unmatched prediction.}
\vspace{-10pt}
\label{fig:supp_representative_improvements}
\end{figure}

Figure~\ref{fig:supp_representative_improvements} pairs each full-precision one-stage detector with its 1-bit counterpart, with the first column giving the ground truth and the full-precision F-ViT reference. Across these examples, BiDASH retains tighter localization after head binarization than the matched OV-FCOS and pooled-cosine baselines. The skateboard shows the gain in localization on an elongated object: after binarization, BiDASH with DSA covers the full skateboard at IoU 0.92, while its pooled-cosine counterpart misses the right tip at 0.62. The keyboard shows the gain in ranking: all three models rank it within the top five at full precision, and only DSA keeps it there after binarization, at 4 against 6 for OV-FCOS and 6 for pooled DASH. At 1 bit, the IoU is 0.92 with DSA and 0.58 with pooled cosine. The elephant shows the gain in localizing the annotated instance when several objects of the same class are adjacent: DSA BiDASH covers it at IoU 0.86, while pooled BiDASH covers only part of it at 0.52. These paired examples indicate that the dense alignment objective can preserve a spatially tight readout when the head is binarized, rather than merely preserving the class score ordering.

\subsubsection{Residual Failure Cases}

\begin{figure}[!t]
\centering
\includegraphics[width=0.92\columnwidth]{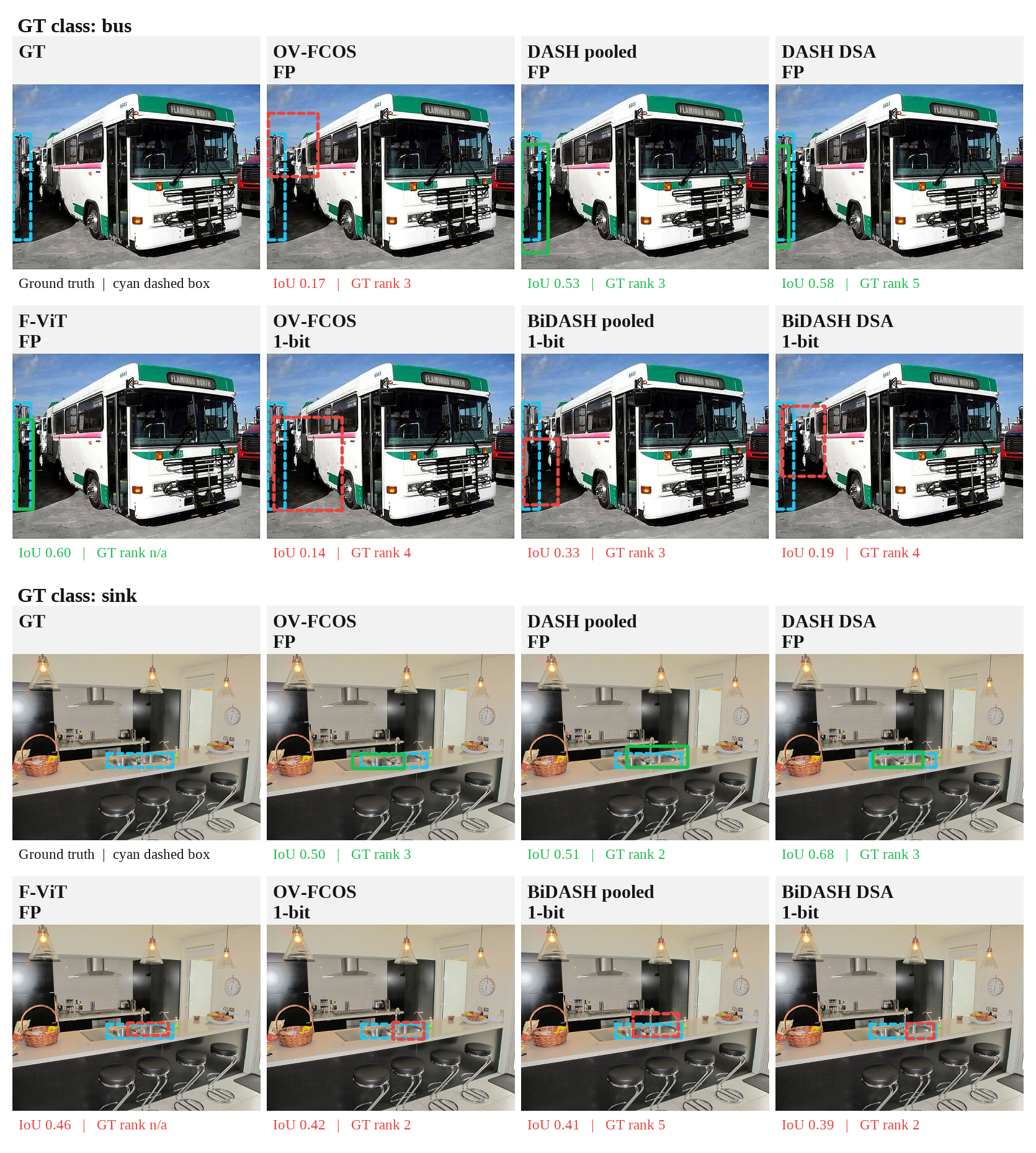}
\caption{Residual difficult cases under head binarization. The full-precision DSA detector localizes the ground-truth object, whereas the 1-bit counterpart produces an unmatched same-class prediction.}
\vspace{-5pt}
\label{fig:failures}
\end{figure}

Figure~\ref{fig:failures} shows difficult instances for which the DSA full-precision detector localizes the target but its 1-bit counterpart does not. In the bus example, the annotated instance is the coach at the far left, of which only a narrow strip is visible. FP DASH follows that visible region at IoU $0.58$. BiDASH expands rightward onto the neighbouring coach and misses the lower part of the target, dropping to $0.19$, and none of the three 1-bit models matches this ground truth. In the sink example, the BiDASH box lands on the sink but covers only its right basin, at IoU $0.39$ against $0.68$ for FP DASH over the full double basin. The rank of both classes still improves under binarization, from fifth to fourth for the bus and from third to second for the sink.

These residual cases mark the boundary of the method rather than contradicting the aggregate results. Partial visibility and neighbouring instances of the same class can make the dense readout sensitive to binary perturbations, and a preserved class rank does not guarantee a correct box. DSA should therefore be interpreted as a robustness improvement that reduces, but does not eliminate, localization failures.

%% file: discussion.tex
\section{Conclusion}

We presented DASH, which preserves open-vocabulary semantics under head binarization through joint architecture and distillation design. LCI-Head reduces dense head computation via local-channel-global interaction, while DSA aligns dense features with frozen crop semantics to stabilize location-wise readouts. On OV-COCO ViT-B/16, the 1-bit variant retains 97.6\% of FP novel AP$_{50}$ and outperforms binary OV-FCOS with lower \ops{}. Dense ranking diagnostics further confirm that DSA reduces FP-to-binary ranking degradation. These results demonstrate that head-level binarization, when paired with architecture and distillation co-design, is a viable path toward efficient open-vocabulary detection, establishing a head-level foundation toward fully binary OVOD. We further deployed the binary head on an ARM device, where the bit-packed implementation reaches 556 ms against 2125.3 ms for its FP counterpart, showing that the binary head delivers a measurable latency gain on real hardware. Extending binarization to the backbone and FPN is the natural next step toward a fully binary open-vocabulary detector.